\documentclass[]{ecai}  % use option [doubleblind] for double blind submission and hiding the authors section

\usepackage{graphicx}
\usepackage{latexsym}
\usepackage{booktabs}
\usepackage{multirow}
\usepackage{float}
\usepackage[caption=false]{subfig}
\usepackage{microtype}

\ecaisubmission      % inserts page numbers. Use only for submission of paper.
\usepackage{amsmath,amssymb,bm}
\newcommand{\oF}{\ensuremath{\mathcal{F}}}
\newcommand{\oS}{\ensuremath{\mathcal{S}}}
\newcommand{\oK}{\ensuremath{\mathcal{K}}}
\newcommand{\Gth}{\ensuremath{\mathcal{G}_\theta}}
\newcommand{\vx}{\ensuremath{\bm{x}}}
\newcommand{\vxi}{\ensuremath{\bm{\xi}}}
\newcommand{\vu}{\ensuremath{\bm{u}}}
\newcommand{\vb}{\ensuremath{\bm{b}}}
\newcommand{\vz}{\ensuremath{\bm{z}}}
\newcommand{\svz}{\ensuremath{\widehat{\bm{z}}}}
\newcommand{\mK}{\ensuremath{\bm{K}}}
\newcommand{\mA}{\ensuremath{\bm{A}}}
\newcommand{\mV}{\ensuremath{\bm{V}}}
\newcommand{\mW}{\ensuremath{\bm{W}}}
\newcommand{\mL}{\ensuremath{\bm{\Lambda}}}
\newcommand{\tX}{\ensuremath{\bm{X}}}
\newcommand{\hvu}{\ensuremath{\hat{\bm{u}}}}
\newcommand{\sO}{\ensuremath{\Omega}}
\newcommand{\rt}{\ensuremath{t}}
\newcommand{\dt}{\ensuremath{{\Delta t}}}
\newcommand{\rT}{\ensuremath{T}}

\newcommand{\DFT}{\ensuremath{\mathit{DFT}}}
\newcommand{\fSS}{\ensuremath{\mathit{SS}}}
\newcommand{\MLP}{\ensuremath{\mathit{MLP}}}
\newcommand{\IDFT}{\ensuremath{\mathit{IDFT}}}
\newcommand{\LINEAR}{\ensuremath{\mathit{LINEAR}}}
\newcommand{\KOOPMAN}{\ensuremath{\mathit{KOOPMAN}}}
\newcommand{\Loss}{\ensuremath{\mathcal{L}}}
\newcommand{\MSE}{\ensuremath{\bm{\mathit{MSE}}}}
\newcommand{\IN}{\ensuremath{\mathit{in}}}
\newcommand{\OUT}{\ensuremath{\mathit{out}}}
\newcommand{\G}[1]{\textbf{G#1}}

\begin{document}

\begin{frontmatter}

\title{FourKoopNet: Learning Reusable Representations of Weather Dynamics with Koopman Evolution}

\author{\snm{Liu}~\fnms{Zai}}
\author{\fnms{Iraklis}~\snm{Klampanos}}

\address{University of Glasgow}

\begin{abstract}
% Why did we do this
Deep learning weather models are usually trained to forecast at one fixed lead time, while the real atmosphere changes continuously. The learned weather trend also remains in their weights, with no mechanisms to encode it in latent space, making it hard to reuse both at other lead times and for other weather-related tasks.
% What did we do & How did we do it
We present FourKoopNet, a model that can forecast any moment within the next $48\,\text{hours}$. We extend an existing model, FourCastNet, with a layer based on Koopman theory, according to which a nonlinear system evolves linearly in a space of suitable features of its state. For each area, the encoder stores the local weather trend in a latent vector, the Koopman evolution layer moves this latent forward in time, and the decoder turns it into forecasts. We train the model on weather data $6\,\text{hours}$ apart, and test it at the hours in between. We then retrain only the decoder to forecast up to $44$ days ahead, and separately add knowledge of climate classes to the latent.
% What did we find
At the hours in between, FourKoopNet loses less skill than linear interpolation for quickly changing variables, such as geopotential and wind. For unrolling into subseasonal-to-seasonal leads, it has a small advantage over FourCastNet from day $2$--$5$ to day $15$. For the other task, knowledge of climate classes can be transferred to the latent, with a change in anomaly correlation coefficient (ACC) of at most $0.001$. In exchange, at short leads its ACC is $0.3\%$ to $2.1\%$ lower than that of FourCastNet.
% What do we think it means
These results suggest that a latent that holds the weather trend can be reused both at other lead times and for other tasks.
\end{abstract}

\end{frontmatter}

\begin{figure*}[t]
\centerline{\includegraphics[width=6in]{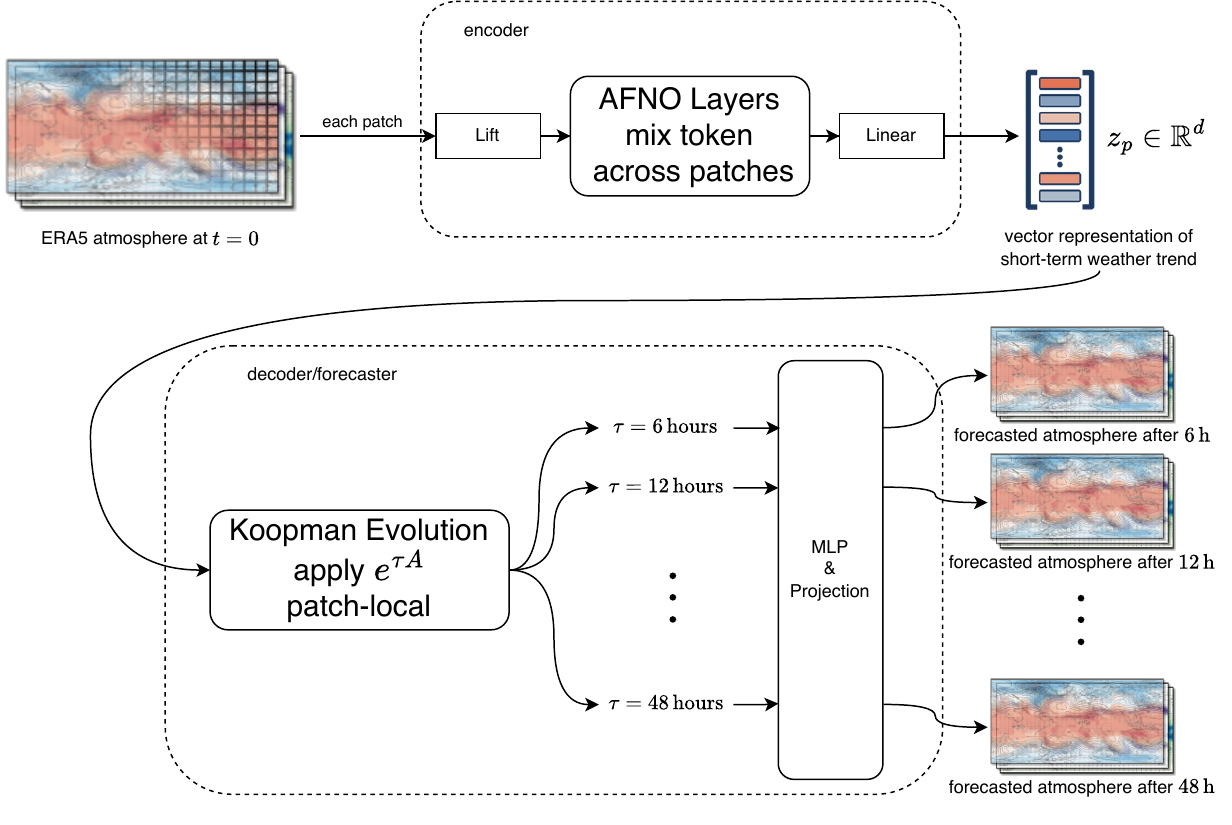}}
\caption{FourKoopNet, an encoder-forecaster DLWP that encodes patch-local weather trends into a latent representation and decodes a continuous field from it.}
\label{fig:overall}
\end{figure*}

\section{Introduction and Motivation}

Deep learning weather prediction (DLWP) models are commonly trained to forecast the atmosphere at a single fixed lead time, such as $6\,\text{hours}$ ahead. In doing so, they learn a representation of how the weather changes over this specific time interval. However, this representation is hard to reuse, both at other lead times and for other weather-related tasks. We call the first kind of reuse \emph{within-task generalisation} and the second \emph{cross-task generalisation}.

\emph{Within-task generalisation.} This means performing the same task on data that differs from the training data, also known as out-of-distribution generalisation. In this research, we focus on lead times unseen during training. Neural operators~\cite{guibas2022afno} work at different grid resolutions, but this flexibility usually holds only in space and not in time. To forecast further ahead, a fixed-lead model is usually unrolled autoregressively. This reuses the representation learned in the model weights, but only reaches integer multiples of the training lead time. There is no natural way to forecast in between, e.g., at half of the training lead time. In addition, short- to medium-range forecasters are found to lose their skill when unrolled to subseasonal-to-seasonal (S2S)~\cite{s2s} leads~\cite{chaosbench}.

\emph{Cross-task generalisation.} This means reusing the knowledge learned by a model for a different task, also known as transferability. Most research in this direction reuses the latent representation, through linear probing, fine-tuning or multi-task heads. However, fixed-lead models learn to map one field to another, and by default the knowledge of how the weather changes stays in the model weights instead of the latent. A latent that represents the weather trend would make this knowledge reusable for a wider range of weather-related tasks.

We hypothesise that the limits on both kinds of generalisation share a common cause. A fixed-lead model learns to map one snapshot of the atmosphere to a later one, while the real atmosphere changes continuously. If a model instead has to forecast a continuous field from a latent \vz{} alone, it should learn to encode the short-term weather trend in \vz{}. We therefore adopt an encoder-forecaster architecture~\cite{shi2015convlstm,shi2017trajgru}, with \vz{} as the only link between the two parts. Our design has three goals:
\begin{itemize}
  \item \G{1}: The model can forecast at any lead time within the training horizon by decoding from \vz{}.
  \item \G{2}: The model can forecast beyond the training horizon, up to S2S leads, with only the decoder retrained.
  \item \G{3}: \vz{} can be reused for weather-related tasks other than forecasting.
\end{itemize}
\G{1} and \G{2} target within-task generalisation, while \G{3} targets cross-task generalisation.

Koopman theory~\cite{koopman} states that a nonlinear dynamical system can be described by a linear operator acting on suitable functions of its state, called observables. In general, this requires infinitely many observables, but a finite set learned from data can approximate the dynamics well~\cite{lusch2018nonlinear}. This suits our goals for three reasons. First, if the observables evolve linearly in continuous time with a generator \mA{}, their values at any lead time $\tau$ follow from applying the matrix exponential $e^{\tau\mA}$ to their initial values, so the model can forecast at lead times between the trained ones (\G{1}). Second, each pair of eigenvalues of \mA{} gives a decay time and a period to a pair of features in \vz{}. This can be used to encourage \vz{} to hold fast- and slow-moving parts of the weather in separate features, so that the decoder can damp the fast-moving features once they are no longer predictable and keep the slow-moving ones (\G{2}). Third, since \mA{} is a single linear map shared by all states, any state-dependent information about how the weather will change must be held in \vz{} rather than in the model weights, where other tasks can read it (\G{3}).

We build FourKoopNet on FourCastNet~\cite{fourcastnet}, an Adaptive Fourier Neural Operator (AFNO)~\cite{guibas2022afno} model that forecasts $6\,\text{hours}$ ahead. FourKoopNet instead forecasts any moment within the next $48\,\text{hours}$. To do so, it adds a Koopman evolution layer and a tail MLP after the AFNO blocks, as shown in Figure~\ref{fig:overall}. We train the model on frames $6\,\text{hours}$ apart, and test it at hourly lead times (\G{1}). We then retrain only the decoder to damp features that are no longer predictable, and test the model up to $44$ days ahead (\G{2}). Finally, we add knowledge of the K\"oppen climate classes~\cite{kgmap} to \vz{}, with almost no effect on forecast accuracy (\G{3}).

We face three main challenges, and solve each with a design choice.
\begin{itemize}
  \item \emph{Nonlinear changes between frames.} The atmosphere changes nonlinearly, so a model cannot simply scale one frame to get another. Following Koopman theory~\cite{koopman}, we represent these changes with extra dimensions in \vz{}, so that a linear operation can move \vz{} forward in time.
  \item \emph{Failure modes in training.} The model can forecast any moment, while the loss only checks a few lead times. Training can fit these lead times and fail in between. We limit the parameters of the Koopman evolution layer to rule out such solutions.
  \item \emph{Lower predictability at longer leads.} The atmosphere is chaotic \cite{lorenz1969predictability}, so errors grow with lead time, and those at long leads tend to dominate the loss. We balance the contributions of the different trained lead times to the loss by employing a Gaussian negative log-likelihood (NLL) loss~\cite{nix1994nll,kendall2018nll}, and let the tail MLP learn the climatology.
\end{itemize}

Experiments show that FourKoopNet works well on \G{1} and \G{3}, and is marginally better than FourCastNet on \G{2}. For \G{1}, it can forecast at unseen hourly lead times with more plausible structure than linear interpolation. For \G{2}, it starts slightly behind the unrolled FourCastNet, but is ahead of it from day $2$--$5$ to day $15$. For \G{3}, we succeeded in transferring knowledge of the K\"oppen climate classes to \vz{} without hurting model performance. These abilities come at a small cost: at short leads, the anomaly correlation coefficient (ACC) of FourKoopNet is $0.3\%$ to $2.1\%$ lower than that of FourCastNet. These results suggest that latent-space representation learning helps the model achieve both within-task and cross-task generalisation.

\section{Related Work}

FourCastNet~\cite{fourcastnet} is a global DLWP model. It is a vision transformer (ViT)~\cite{vit} that uses AFNO~\cite{guibas2022afno} blocks to mix information between patches in the spectral domain. The model is first trained to forecast $6\,\text{hours}$ ahead, and then fine-tuned on two such steps in a row. It is unrolled to forecast further ahead. A separate model forecasts precipitation from its output. We base our model on FourCastNet, and extend it to continuous lead times, longer leads, and other weather-related tasks.

ConvLSTM~\cite{shi2015convlstm} and TrajGRU~\cite{shi2017trajgru} are the first encoder-forecasters for weather. Both forecast rainfall a few hours ahead from radar maps. An encoder compresses the past frames into a latent, and a forecaster unfolds this latent into future frames. ConvLSTM adds convolutions to an LSTM, so that each location is updated from its neighbours. TrajGRU uses a GRU instead, and learns which neighbours each location should be updated from. Our model also forecasts from a latent, but differs from them in two ways. First, ConvLSTM and TrajGRU forecast a sequence of frames at a fixed time step, and cannot forecast in between. FourKoopNet learns an operator that takes any lead time within the training horizon. Second, the LSTM or GRU rewrites the latent at every step, so the knowledge of how the weather changes can stay in the weights of the forecaster.

Lusch et al.~\cite{lusch2018nonlinear} learn Koopman features with a deep autoencoder, and move them forward with a matrix made of $2\times2$ blocks that decay and rotate, as in \eqref{eq:block}. Unlike our model, their blocks advance one fixed time step, and their eigenvalues are predicted from the features by an auxiliary network. Ours take any lead time, and are shared by all states, so that information on how the weather changes is held in the latent.

KNO~\cite{xiong2024kno} is a neural operator that solves PDEs with Koopman theory~\cite{koopman}. It encodes the input into features, and keeps only their low frequencies with a Fourier transform. It then moves them forward in time by applying the same learned linear layer several times. A convolutional branch brings back the high frequencies, and a decoder produces the forecast. The authors derive this design step by step from Koopman theory, and state its assumptions. KNO inspired us to forecast between the training frames.

KoopmanLab~\cite{xiong2023koopmanlab} extends KNO with ViT-KNO, a ViT similar to FourCastNet~\cite{fourcastnet} that forecasts ERA5~\cite{era5} up to $8$ days ahead. It is the closest prior work to ours. However, its Koopman operator advances one fixed time step, and its convolutional branch lets information bypass the latent. FourKoopNet instead learns a generator to forecast between the training frames, and passes all information through the latent.

Grozavescu et al.~\cite{grozavescu2026ctkae} propose a continuous-time Koopman autoencoder, which also learns a linear generator and forecasts at any lead time with a matrix exponential, as in \eqref{eq:koopman}. It encodes the whole field into a single latent, and its generator is a matrix that a low-rank module adapts to the physical parameters of each flow. Our model instead gives each patch its own latent, evolves each of them separately with one generator made of the blocks in \eqref{eq:block}, and is applied to the global atmosphere up to S2S leads.

FlowDMD~\cite{meng2024flowdmd} builds on dynamic mode decomposition (DMD), which uses data to describe a system as a set of modes. Each mode grows, decays or rotates at its own rate. To handle nonlinear systems, DMD needs features that change linearly over time, which are hard to choose by hand. FlowDMD learns these features with an invertible neural network. Running the same network backwards turns the features into the state again, so there is no separate decoder to train. The authors show that this makes the forecasts more accurate on several nonlinear systems. Our model shares the idea of learning features that evolve linearly, and we write the Koopman matrix in its eigenbasis form similar to DMD.

ChaosBench~\cite{chaosbench} is a benchmark for S2S forecasts up to $44$ days ahead. It finds that DLWP models built for shorter leads become worse than climatology when unrolled to S2S leads, while models that forecast a long lead directly perform better than unrolled ones. These findings show that unrolling can generalise a model to longer leads, but only to a limited extent. Our work evaluates \G{2} against ChaosBench.

Evidence transfer~\cite{davvetas2022et} adds outside knowledge to a latent that was learned without labels. It has two steps. First, an autoencoder learns the latent by reconstructing its input. Then, the model is also trained to predict labels from an external task, called evidence, while it keeps reconstructing its input. The authors show that useful evidence improves the latent, while poor evidence does little harm. Our work brings evidence transfer to a forecasting model, where the latent is learned mainly by forecasting the weather. This allows us to evaluate \G{3}.

\section{Preliminaries}

\subsection{Weather as a time-dependent PDE}

Let $\vu(\vx,\rt)$ denote the atmospheric state at location $\vx$ and lead time \rt{}. All locations together form the domain $\sO = \mathbb{S}^2 \times I$, where the sphere $\mathbb{S}^2$ represents the Earth's surface and the bounded interval $I \subset \mathbb{R}$ represents the vertical extent of the atmosphere. Forecasting the weather means finding how this state evolves from a known starting point, which is an initial value problem:
\begin{equation}
\begin{aligned}
  \frac{\partial \vu}{\partial \rt} &= \oF(\vu), && \vx \in \sO,\; \rt \in (0,\rT], \\
  \vu(\vx, 0) &= \vu_0(\vx), && \vx \in \sO,
\end{aligned}
\label{eq:ivp}
\end{equation}
where \oF{} is the operator that describes how the state changes over time, $\vu_0$ is the known initial state, and \rT{} is the longest lead time considered.

\begin{figure*}[t]
\centering
\subfloat[RMSE at each lead, relative to the model's own RMSE at $+6\,\text{h}$ ($\downarrow$ is better).]{\includegraphics[width=6.5in]{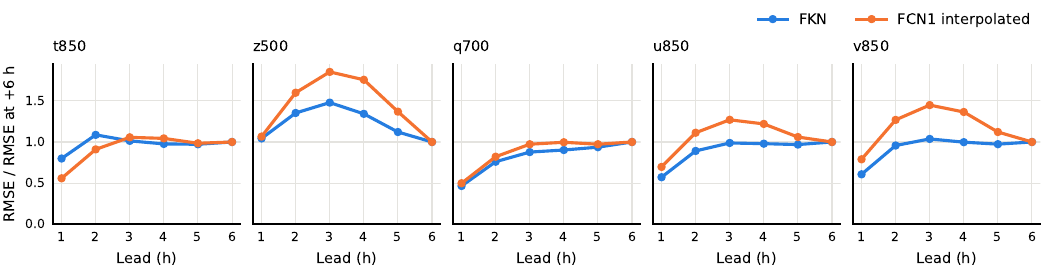}}\\
\subfloat[Left: Selected cases at $+3\,\text{h}$, initialised at 12:00 UTC on 14 July 2022. Right: The forecast errors against ERA5, with the absolute RMSE over the region shown.]{\includegraphics[width=7in]{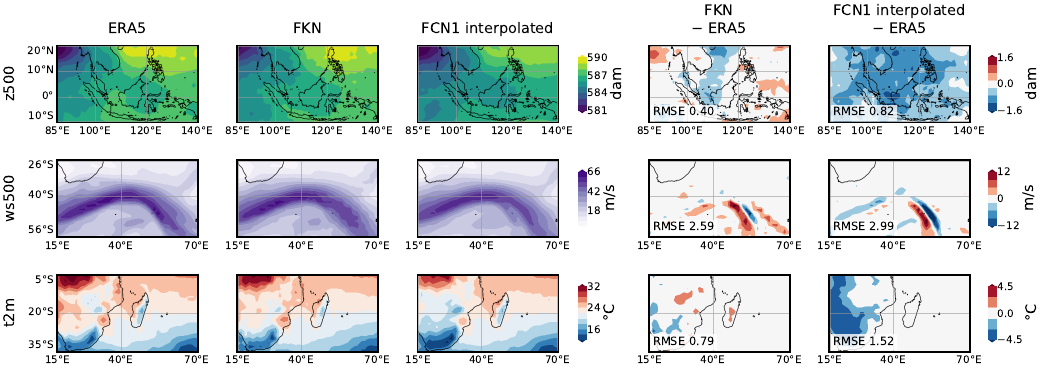}}\vspace{-6pt}
\caption{Zero-shot forecasting at hourly lead times, with both models trained only on $6$-hourly frames. FKN decodes each lead time directly, while FCN1 is linearly interpolated. We denote FourKoopNet as FKN and our trained FourCastNet baseline as FCN1.}
\label{fig:zs}
\end{figure*}

\subsection{Fixed-lead forecasters}

We write $\vu(\rt)$ for the state of the whole atmosphere at time \rt{}. Let $\oS_\tau$ denote the solution operator of \eqref{eq:ivp}, which takes the state at one time and returns the state a time $\tau$ later, so that $\vu(\rt + \tau) = \oS_\tau\,\vu(\rt)$. Machine learning forecasters are commonly trained for a single fixed lead time \dt{}~\cite{fourcastnet}. Such a forecaster is a neural network \Gth{} with learned parameters $\theta$. It approximates the solution operator for this lead time only, i.e., $\Gth \approx \oS_\dt$.

To forecast beyond \dt{}, the standard approach is autoregressive unrolling, which applies \Gth{} repeatedly and feeds each forecast back in as the next input. Writing $\hvu(\rt)$ for the forecast of $\vu(\rt)$, and $\Gth^{(k)}$ for \Gth{} applied $k$ times, this gives:
\begin{equation}
\begin{aligned}
  \hvu(\dt) &= \Gth(\vu_0), \\
  \hvu(2\dt) &= \Gth(\hvu(\dt)) = \Gth(\Gth(\vu_0)), \\
  &\;\;\vdots \\
  \hvu(k\dt) &= \Gth^{(k)}(\vu_0).
\end{aligned}
\end{equation}

Even with unrolling, \Gth{} is incapable of continuous-time forecasting. The solution operators form a semigroup $\oS = \{\oS_\tau\}_{\tau \ge 0}$, in which advancing the state by $\tau_1$ and then by $\tau_2$ is the same as advancing it by $\tau_1 + \tau_2$ at once, i.e., $\oS_{\tau_1 + \tau_2} = \oS_{\tau_2}\,\oS_{\tau_1}$. This semigroup has a member for every real lead time $\tau \ge 0$, but \Gth{} approximates only one of them, $\oS_\dt$. Unrolling therefore only reaches the lead times $\{k\dt : k = 1, 2, \dots\}$ and none in between. Nevertheless, the forecasts $\hvu(k\dt)$ remain plausible when $k$ is small. This suggests that the representation \Gth{} learns for $\oS_\dt$ also contains information shared with the rest of \oS{}.

This shared information would be easier to reuse if it were in the latent, i.e., the features that the model computes from each input. However, nothing in fixed-lead training forces it into the latent, so by default it stays in the model weights. We next illustrate this using FourCastNet as an example.

\subsection{FourCastNet, our base model}

FourCastNet~\cite{fourcastnet} is a global short- to medium-range weather forecasting model built on a vision transformer (ViT)~\cite{vit}. Its input is the state $\vu(\rt)$ sampled on a grid, given as a tensor $\vu_\rt \in \mathbb{R}^{H \times W \times c}$ with one channel per variable. The ViT encoder first divides the input into an $h \times w$ grid of small, non-overlapping patches of size $p \times p \times c$. It then maps each patch to a vector in $\mathbb{R}^d$, called a token, and adds a position embedding that tells the model where the patch is. All tokens together form a tensor $\tX \in \mathbb{R}^{h \times w \times d}$, which goes through a series of AFNO blocks~\cite{guibas2022afno}. Let \vxi{} denote a point in the spectral domain. Each block lets the tokens exchange information in the following form:
\begin{equation}
  \tX_\OUT = \IDFT(\fSS(\MLP([\DFT(\tX_\IN)]_{\vxi}))) + \tX_\IN
\label{eq:afno}
\end{equation}
Here, \DFT{} is the discrete Fourier transform over the two spatial dimensions, and \IDFT{} is its inverse. \MLP{} is applied to each point \vxi{} separately, with the same block-diagonal weight matrices for all points. \fSS{} is the soft-thresholding and shrinkage operation, which pulls values towards zero and sets small ones to zero. Finally, the ViT decoder turns each token back into a patch with a linear layer, and the patches are put together to form the forecast of the next frame, $\hvu_{\rt+\dt}$.

Each token in \tX{} is a vector $\vz \in \mathbb{R}^d$ in a lifted latent space. The model has no information bottleneck, i.e., no layer that limits how much information can pass through. The \MLP{} in \eqref{eq:afno} works in the spectral domain. At each point \vxi{}, it can be written as:
\begin{equation}
  \svz_\OUT = \mW_{2}\,\phi(\mW_{1}\,\svz_\IN + \vb_{1}) + \vb_{2}
\label{eq:smix}
\end{equation}
where $\svz_\IN = [\DFT(\tX_\IN)]_{\vxi}$ and $\phi$ is an activation function. Nothing forces the information shared across \oS{} into the latent. By default, it would therefore be learned in $\mW_1$, $\mW_2$, $\vb_1$ and $\vb_2$, which are part of the parameters $\theta$. For example, consider advection by a uniform, constant wind $\bm{c}$. Within one patch, it shifts the pattern by a small distance, which is a linear map on the token's channels that is the same for every patch. Since this map does not depend on location, it does not depend on \vxi{} either, so it can be learned in the shared $\mW_1$ and $\mW_2$. Movement across patches needs a different phase factor at each \vxi{}, and emerges from the nonlinearities over the stacked blocks. Real advection is nonlinear, since the wind is itself part of the state, but the point remains: how the model moves patterns is stored in $\theta$, not in \svz{}. Suppose we want to reuse this information within the same model, e.g., to make the fast-moving parts decay more quickly than the slow-moving parts in the decoder. Something in training would then need to move the information from $\theta$ into \svz{}, and through \IDFT{} into \vz{}.

\section{Model Design}

\begin{figure*}[t]
\centering
\subfloat[RMSE ($\downarrow$ is better)]{\includegraphics[width=4.4in]{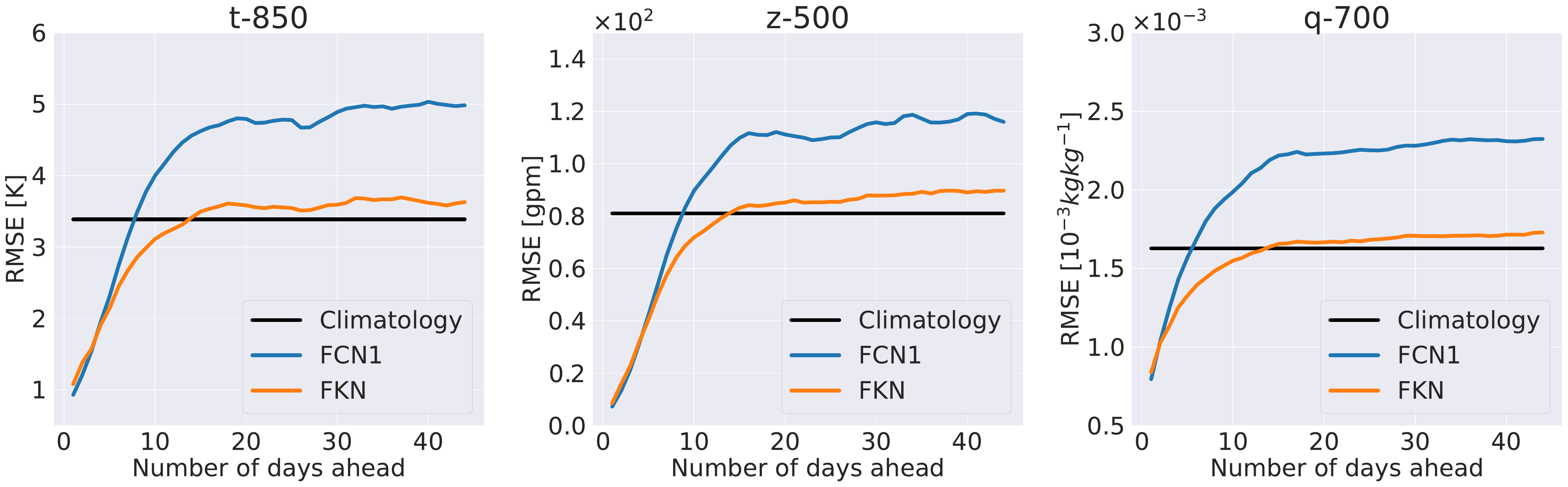}}\\
\subfloat[ACC ($\uparrow$ is better)]{\includegraphics[width=4.5in]{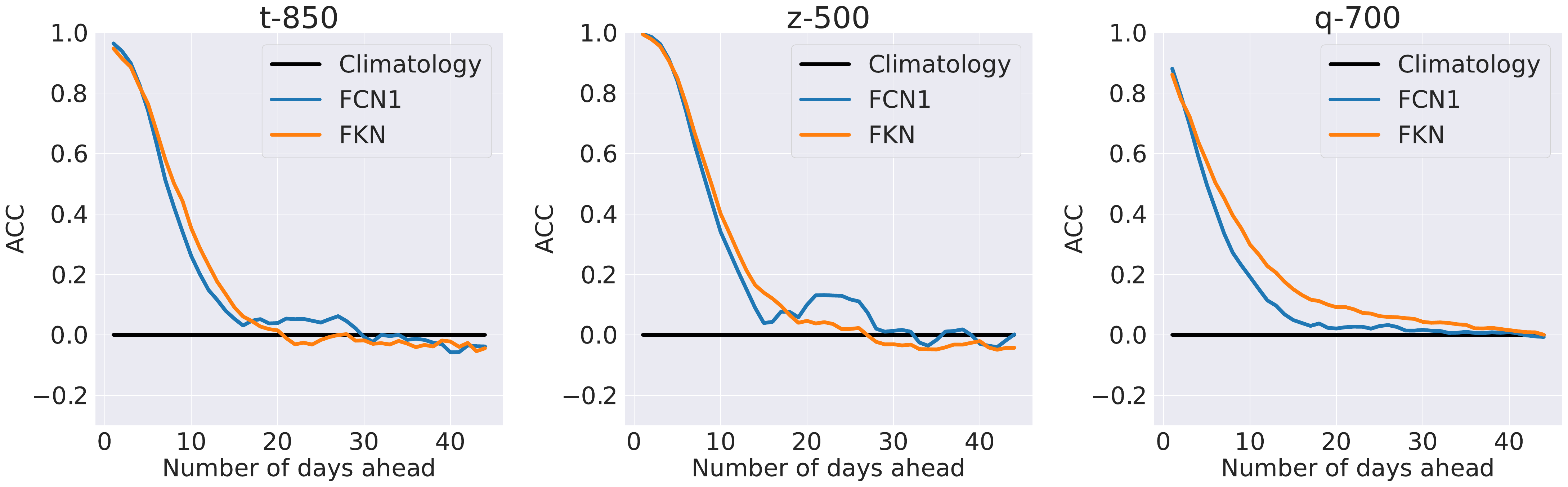}}\\
\subfloat[MS-SSIM ($\uparrow$ is better)]{\includegraphics[width=4.4in]{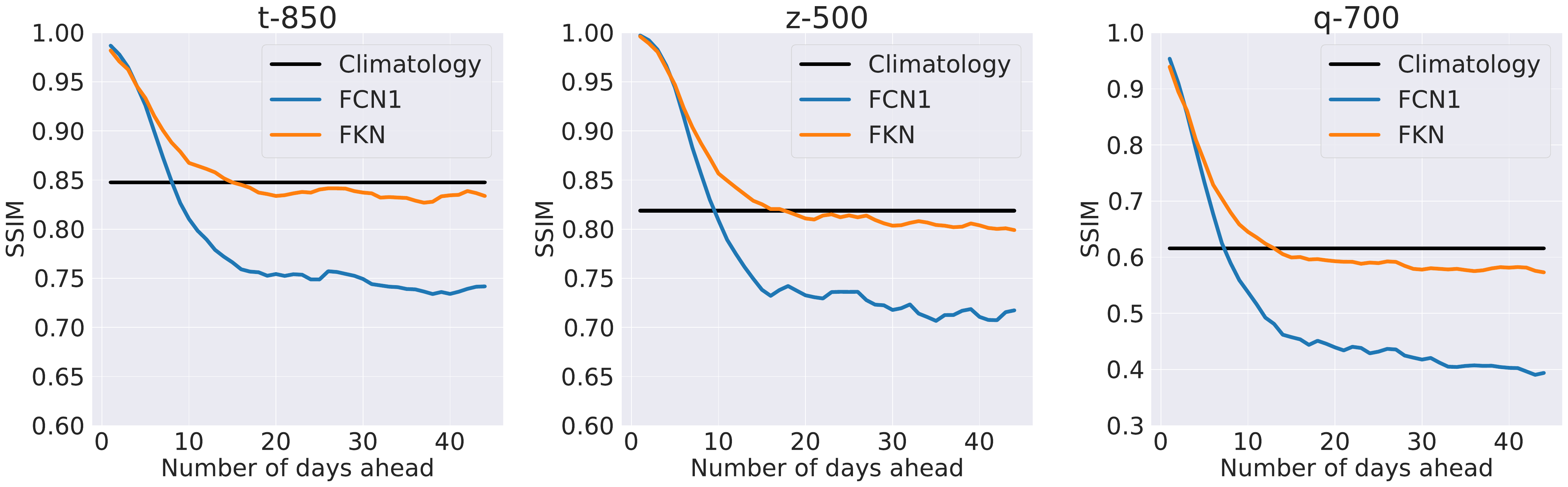}}\vspace{-6pt}
\caption{S2S forecasts up to $44$ days ahead, evaluated with ChaosBench. FKN is the post-trained model, and the black line marks climatology.}
\label{fig:s2s}
\end{figure*}

\subsection{Model structure}

FourKoopNet is a ViT~\cite{vit} made of two parts, an encoder and a forecaster~\cite{shi2015convlstm,shi2017trajgru}, as shown in Figure~\ref{fig:overall}. The encoder mixes information between patches with AFNO blocks~\cite{guibas2022afno}, and outputs one latent vector $\vz_p$ for each patch. The forecaster moves each $\vz_p$ forward in time with a Koopman evolution layer, and then turns it into forecasts with a tail MLP and a projection. Without the Koopman evolution layer and the tail MLP, and with only one forecasted frame, FourKoopNet would have the same structure as our base model, FourCastNet.

\emph{Overall architecture.} The encoder follows FourCastNet~\cite{fourcastnet}, with a ViT backbone and AFNO blocks. After the encoder, we insert the Koopman evolution layer and the tail MLP, followed by the projection that turns tokens back into patches. The Koopman evolution layer takes $\vz_p$ and a lead time $\tau$, and outputs a token for that lead time. Given several values of $\tau$, it outputs one token for each of them. The tail MLP and the projection then decode each token separately, so the model can forecast a series of frames in one inference pass. For each patch, all frames are decoded from the same $\vz_p$, and the forecaster cannot look at any other patch. This forces the encoder to store in $\vz_p$ a representation of the local weather trend that covers the whole horizon.

\emph{Koopman evolution.} The atmosphere evolves nonlinearly, so a model cannot simply scale one forecast step to reach another lead time. Koopman theory~\cite{koopman} offers a way around this. A nonlinear system becomes linear if we follow enough features of its state, instead of the state itself. The linear operator that moves these features forward by a time $\tau$ is called the Koopman operator $\oK^\tau$. For the Koopman operator to capture general nonlinearities in evolution, it needs infinitely many features. We approximate it with the $d$ features in $\vz_p$, so that $\oK^\tau$ becomes a matrix $\mK^\tau$~\cite{meng2024flowdmd,xiong2024kno}. The encoder does the nonlinear work of finding useful features, and moving them forward in time is then only a matrix multiplication. Learning $\mK^\tau$ directly would again tie the model to one lead time. We instead learn the generator \mA{}, a single matrix that describes how the features change at each instant, and compute $\mK^\tau$ from it:

\begin{equation}
  \mK^{\tau} = e^{\tau \mA} = \mV e^{\tau \mL} \mV^{-1}
\label{eq:koopman}
\end{equation}

where the columns of \mV{} are the eigenvectors of \mA{}, and \mL{} is the diagonal matrix of its eigenvalues. One learned \mA{} thus covers every real lead time $\tau$ within the training horizon, including those between the trained frames, without unrolling. In addition, $\mK^{\tau_1 + \tau_2} = \mK^{\tau_2}\,\mK^{\tau_1}$ holds exactly for any \mA{}. The semigroup property of \oS{} is therefore built into the evolution, and does not have to be learned from data. We restrict \mA{} to real matrices that are diagonalisable over the complex numbers, with eigenvalues in pairs $\sigma_j \pm i\omega_j$. There is one pair for every two features, so $j = 1, \dots, d/2$ and $d$ is even. Each pair can be written with real numbers only, as a $2\times2$ block. With \mV{} and \mL{} rewritten in this real form, $e^{\tau \mL}$ has these blocks along its diagonal and zeros elsewhere. Its $j$-th block is:

\begin{equation}
  {[e^{\tau \mL}]}_{j} = e^{\sigma_j\tau}\,
  \begin{pmatrix}
    \cos \omega_j\tau & -\sin \omega_j\tau \\
    \sin \omega_j\tau & \cos \omega_j\tau
  \end{pmatrix}
\label{eq:block}
\end{equation}

The learned parameters here are $\sigma_j$ and $\omega_j$ for every pair. To forecast $n$ lead times $\tau_1, \dots, \tau_n$, the same input $\vz_\IN \in \mathbb{R}^d$ is evolved to each of them directly, giving $n$ tokens stacked as $\vz_\OUT \in \mathbb{R}^{n \times d}$. We call this step Koopman conditioning. For each lead time $\tau_i$, it is written as:

\begin{equation}
  {[\vz_\OUT]}_i = \KOOPMAN(\vz_\IN, \tau_i) = e^{\tau_i\mL}\,\vz_\IN
\label{eq:cond}
\end{equation}

The complete Koopman evolution layer adds one learned linear layer before this step and one after it. They take the place of $\mV^{-1}$ and $\mV$ in \eqref{eq:koopman}, respectively:
\begin{equation}
\begin{aligned}
  {[\vz_\OUT]}_i &= \LINEAR(\KOOPMAN(\LINEAR(\vz_\IN), \tau_i)) \\
            &= \mW_2\,e^{\tau_i\mL}\,\mW_1\,\vz_\IN
\end{aligned}
\label{eq:koopman-layer}
\end{equation}
We do not force $\mW_1$ and $\mW_2$ to be inverses of each other. The forecasted frames are decoded directly from $\vz_\OUT$, so there is no need to return to the latent space of $\vz_\IN$. The second linear layer can then be merged with the first layer of the tail MLP, so $\mW_2$ serves as both.
 
\emph{Tail MLP.} The tail MLP comes after the Koopman evolution layer. It is conditioned on climatology keys, i.e., the date and time of the forecasted frame and the location of the patch center. It has two roles. First, it learns the climatology, which is the usual weather for a given date, time and place. The rest of the model then only has to predict how the weather differs from the usual. Second, it corrects the errors left by the Koopman evolution. Koopman neural operators (KNOs)~\cite{xiong2024kno} work on smooth fields, since they keep only the low frequencies, and they use a convolutional branch to keep the fine details. In a multi-frame encoder-forecaster, however, such a branch would let information bypass $\vz_p$. We therefore leave this correction to the tail MLP.

\emph{The AFNO blocks become a local weather trend encoder.} The Koopman evolution layer is the only part of the model that connects the forecasted frames, and it can only apply linear steps to $\vz_p$. The AFNO blocks therefore have to capture the nonlinear changes between frames, and store them as extra dimensions of $\vz_p$. The local weather trend, e.g., the fast- and slow-moving parts at a location, now lives in $\vz_p$ and affects all forecasted frames consistently. Consider again the advection example given after \eqref{eq:smix}. Within the horizon, weather patterns move into a patch from the patches around it. The forecaster has to reproduce these patterns, but it never sees the other patches. The AFNO blocks are therefore forced to describe in $\vz_p$ how the adjacent patches change, by encoding their derivatives as extra dimensions. In this way, the learned representation of local weather trends, which in FourCastNet is spread over the weights \mW{} in \eqref{eq:smix}, is moved into $\vz_p$.

\subsection{Training strategy}

We train the model to forecast $n = 8$ frames in one inference pass, at the lead times $\tau_i \in \{6, 12, \dots, 48\,\text{hours}\}$.

\emph{Gaussian negative log-likelihood (NLL) loss.} The weather becomes less predictable at longer lead times~\cite{lorenz1969predictability}. Under a plain MSE loss, the large errors at these lead times would dominate the training. We instead use a Gaussian NLL loss~\cite{nix1994nll}, with one learned variance for each lead time~\cite{kendall2018nll}:
\begin{equation}
  \Loss = \sum_{i=1}^{n} \left( \log \sigma_i^2 + \frac{1}{\sigma_i^2} \MSE_i \right)
  \label{eq:nll}
\end{equation}
where $\MSE_i$ is the mean squared error at lead time $\tau_i$, and $\sigma_i^2$ is the learned variance for that lead time. A lead time with larger errors learns a larger variance, which lowers its weight $\frac{1}{\sigma_i^2}$ in the loss. The term $\log \sigma_i^2$ prevents the variance from growing uncontrollably.

\emph{Reconstruction with bounded variance.} The model is also trained to reconstruct its input at $\tau_0 = 0$. This is necessary for it to learn how the atmosphere evolves between the input and the first forecasted frame at $\tau_1 = 6\,\text{hours}$. The variance of the reconstruction, $\sigma_0^2$, is not allowed to fall below that of the first forecasted frame, i.e., $\sigma_0^2 \ge \sigma_1^2$. Reconstruction loss shrinks much faster than forecasting loss, so without this bound its variance would become very small. Its weight in the loss would then be so large that the model would only learn to reconstruct.

\emph{Enforced bounds on $\sigma$ and $\omega$.} Training can fail in several ways if $\sigma_j$ and $\omega_j$ are free to take any value. We therefore bound them in three ways.
\begin{itemize}
  \item \emph{Every pair decays.} We require $\sigma_j < 0$. Without this bound, the loss becomes too large for training to converge. The bound is reasonable because the tail MLP learns the climatology, so the Koopman evolution only carries the difference from it. We assume that this difference fades as the weather becomes less predictable.
  \item \emph{No pair decays too fast.} We require $e^{\sigma_j\Delta\tau} > \frac{1}{2}$, where $\Delta\tau = 6\,\text{hours}$ is the interval between frames. No pair can then lose more than half of its value from one frame to the next. Without this bound, a pair can collapse into a pointwise bias, which corrects the first frame and has no effect on the others.
  \item \emph{No pair rotates too fast.} We require $\frac{2\pi}{|\omega_j|} \ge 24\,\text{hours}$, so each turn takes at least one day. Without this bound, the pairs can collapse into Dirac-$\delta$-like pulses, which fit the weather at every trained lead time but not in between. This bound also satisfies the Nyquist limit with extra headroom.
\end{itemize}

\emph{Initialisation of spectral parameters.} We find that $\omega_j$ passes through many local minima of the loss during training. We therefore initialise the $\omega_j$ so that their periods $\frac{2\pi}{|\omega_j|}$ are evenly spaced from $24\,\text{hours}$ to $4\,\text{days}$, which lets training start smoothly.

\section{Experimental Evaluation}

\subsection{Experiment setup}

We train FourKoopNet on the ERA5 global reanalysis dataset~\cite{era5}. We use the version provided by WeatherBench2~\cite{weatherbench2}, which is downsampled by a factor of six to a resolution of $1.5^\circ\times1.5^\circ$. We use a patch size of $2\times2$, so that each patch in the ViT backbone covers a $3^\circ\times3^\circ$ latitude-longitude cell. The original grid is $121\times240$. Because $121$ is odd, its latitude rows cannot be evenly divided into $2\times2$ patches. We therefore drop the last latitude row, as in the original FourCastNet~\cite{fourcastnet}, and obtain a $120\times240$ grid.

We set the horizon of a single inference pass of FourKoopNet to $48\,\text{hours}$, covered by $8$ evenly spaced frames at the same $6\,\text{hour}$ interval as FourCastNet~\cite{fourcastnet}. Two full days is the shortest span that covers both the diurnal cycle and day-to-day changes. We do not train on longer spans, because the nonlinearities that the Koopman evolution cannot capture accumulate with lead time.

Table~\ref{tab:variables} lists the ERA5 variables used by both models. We write a pressure-level variable as its ID followed by its level, e.g., z500 for the geopotential at $500\,\text{hPa}$. We also denote wind speed, derived from u and v, as ws. The selection broadly follows FourCastNet~\cite{fourcastnet}, with pressure levels chosen from those in WeatherBench2~\cite{weatherbench2}. Specific humidity replaces relative humidity, which WeatherBench2 does not provide, and q700 is added because it is a headline variable of ChaosBench~\cite{chaosbench}.

\begin{table}[tb]
\centering
\footnotesize
\setlength{\aboverulesep}{0pt}
\setlength{\belowrulesep}{0pt}
\renewcommand{\arraystretch}{1.25}
\caption{ERA5 variables used by both models.}\label{tab:variables}
\begin{tabular}{l|ll}
\toprule
\textbf{ID} & \textbf{Variable} & \textbf{Levels (hPa)} \\
\midrule
\textbf{sp} & Surface pressure & Surface \\
\textbf{tcwv} & Total column water vapour & Whole column \\
\textbf{u10} & $10\,\text{m}$ eastward wind & Surface \\
\textbf{v10} & $10\,\text{m}$ northward wind & Surface \\
\textbf{t2m} & $2\,\text{m}$ temperature & Surface \\
\midrule
\textbf{z} & Geopotential & 1000, 850, 500, 200, 50 \\
\textbf{t} & Temperature & 850, 500, 200, 50 \\
\textbf{u} & Eastward wind & 850, 500, 200, 50 \\
\textbf{v} & Northward wind & 850, 500, 200, 50 \\
\textbf{q} & Specific humidity & 850, 700, 500, 200, 50 \\
\midrule
\textbf{lsm} & Land-sea mask & Static \\
\bottomrule
\end{tabular}
\end{table}

We use data from 1979 to 2015 for training, 2016 to 2021 for validation, and 2022 for testing. This split allows us to reuse ChaosBench~\cite{chaosbench} for the S2S evaluation. Training uses \emph{epoch subsampling}, where each epoch consists of $5{,}000$ randomly drawn samples. In the base training stage, we train for $100$ epochs with a cosine annealing learning rate schedule and report results from the last epoch. Base training takes roughly $12$ hours on a node with $4$ NVIDIA A6000 GPUs. The training and validation data occupy roughly $160\,\text{GB}$ and must be stored on an SSD to supply the GPUs fast enough.

For comparison, we train the original FourCastNet~\cite{fourcastnet} as the baseline with an identical setup, except that it forecasts only one frame, $6\,\text{hours}$ ahead, per inference pass. Both models use the same lifted dimension $d=768$, and FourCastNet has $12$ AFNO layers. FourKoopNet adds $1$ Koopman evolution layer and $4$ MLP layers, with the adjacent $\LINEAR(\LINEAR(\cdot))$ layers between them merged into one. To rule out a larger parameter count as the cause of the gains shown below, we remove one AFNO layer from FourKoopNet. It therefore has $11$ AFNO layers and slightly fewer parameters than FourCastNet. The separate precipitation model of FourCastNet is not included. Our baseline results are worse than the headline results of the original FourCastNet paper~\cite{fourcastnet}. This is likely because our limited compute resources require a much coarser training resolution and fewer samples per epoch. Hereafter, we denote FourKoopNet as FKN and our trained FourCastNet baseline as FCN1.

\subsection{(\G{1}) Zero-shot forecasting at unseen leads}

The Koopman evolution layer is designed to learn the semigroup property of \oS{}, in which the lead time $\tau$ is a continuous parameter. A trained FKN should therefore accept values of $\tau$ that lie between the frames seen in training. To test this, we evaluate FKN at hourly lead times within the first $6\,\text{hours}$ without any retraining. FCN1 forecasts only at its fixed $6\,\text{hour}$ lead time and has no such ability, so we compare against the linear interpolation between its input and output. The results are shown in Figure~\ref{fig:zs}.

Figure~\ref{fig:zs}(a) shows the RMSE at each lead time divided by the same model's RMSE at $+6\,\text{h}$, a lead time seen in training. This ratio shows how much forecast skill a model loses at unseen lead times. For z500, u850 and v850, FKN has a lower ratio than interpolation at every unseen lead time, and the gap is largest near $+3\,\text{h}$. We hypothesise that FKN is better at these variables because they are dominated by fast-moving features, such as advected patterns and travelling waves, which would be blended incorrectly via linear interpolation. For t850 and q700, FKN shows no clear advantage, probably because these variables are largely dissipative and change smoothly.

Figure~\ref{fig:zs}(b) shows three selected cases at $+3\,\text{h}$, in which the atmosphere does not change linearly between the two surrounding frames.
\begin{itemize}
  \item Case 1: \emph{Semidiurnal atmospheric tide over the Maritime Continent.} FKN forecasts the late-evening peak while interpolation misses it, leading to underestimation covering the whole region.
  \item Case 2: \emph{Jet stream over the southwestern Indian Ocean.} The eastern limb of the jet moves quickly, so interpolation leaves a spurious second branch on its western side, while FKN forecasts a single broader limb.
  \item Case 3: \emph{Evening cooling over southern Africa.} FKN learns the diurnal cycle and keeps the western land warm when the Sun is still up, while interpolation mixes in the colder frame after sunset.
\end{itemize}
In each case, the intermediate state is not the average of the two frames, yet FKN provides a plausible approximation at an unseen $\tau$. These cases support the claim that FKN preserves the semigroup property of \oS{} at lead times between the seen frames.

\subsection{(\G{2}) Reusing the latent at longer leads}

To forecast beyond $48\,\text{hours}$, we unroll FKN by feeding the last frame of each pass back as the input of the next. These inputs become less reliable with each pass, so we post-train FKN to damp features of \vz{} that are no longer predictable. To do this, we insert a diagonal damping layer before each activation layer in the tail MLP. Each layer multiplies every feature by a learned factor of at most $1$, conditioned on $e^{-\eta}$, similar to FiLM~\cite{film} without the bias term. Here, $\eta$ is the time between the current input frame and the most recent real frame from ERA5, so $e^{-\eta}$ measures how \emph{fresh} the generated latent is. We then retrain the whole decoder in Figure~\ref{fig:overall} and keep the encoder frozen. Retraining takes $60$ epochs and unrolls FKN for $5$ passes to cover a $10\,\text{day}$ horizon. All forecasted frames contribute to the loss, with a separate learned variance in \eqref{eq:nll} for each lead time. We expect the decoder to learn which features to damp as $\eta$ grows.

We then evaluate FKN and FCN1 with the ChaosBench framework~\cite{chaosbench} on t850, z500 and q700. The results are shown in Figure~\ref{fig:s2s}. FCN1 is slightly better in the first few days, and FKN overtakes it after $2$--$5$ days. In RMSE and MS-SSIM~\cite{wang2003ssim}, the gap widens until about day $15$, as FKN settles close to climatology while FCN1 degrades well beyond it. The RMSE of FKN stays below that of climatology until about day $14$, compared with $5$ to $9$ days for FCN1. After that, FKN is slightly worse than climatology. ACC is computed on anomalies and therefore shows skill beyond climatology. Between days $5$ and $15$, FKN has a small advantage in temperature and geopotential. In humidity, the advantage is larger and lasts beyond day $30$. In temperature and geopotential, the ACC of FCN1 recovers after about day $17$ and exceeds that of FKN until about day $30$. We suspect that this recovery is spurious, because an anomaly that is lost from the model input should not reappear, and FCN1 remains far worse than climatology in RMSE and MS-SSIM over the same period.

Together with \G{1}, these results suggest that \vz{} is a representation of the weather trend that generalises beyond its training horizon. The encoder is frozen during post-training, so \vz{} still encodes what was learned from $48\,\text{hour}$ forecasts. Retraining only the decoder is nonetheless enough for FKN to outperform FCN1 at leads of $5$ to $15$ days, and at longer leads for humidity. We attribute this to \vz{} carrying the weather trend in features that evolve consistently over time, so the decoder can damp some of them and reuse the rest.

\subsection{(\G{3}) Evidence transfer of K\"oppen climate classes}

\begin{figure}[t]
\centerline{\includegraphics[width=\linewidth]{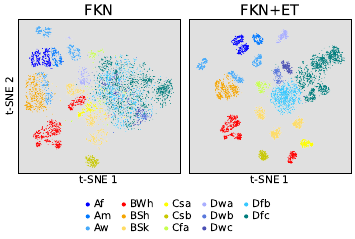}}
\caption{t-SNE~\cite{vandermaaten2008tsne} of \vz{} before (FKN) and after (FKN+ET) evidence transfer, coloured by K\"oppen class. Points are sampled at a $6\times6$ stride from all latents in the held-out year 2022. The $14$ most frequent classes in the sample are shown. Ocean and polar patches are excluded, as they are already obvious from lsm and latitude.}
\label{fig:et}
\end{figure}

Evidence transfer (ET)~\cite{davvetas2022et} adds domain knowledge to a learned latent representation. It attaches a prediction head for categorical labels from an external task, called \emph{evidence}, and trains it jointly with the original task using an added cross-entropy loss. The K\"oppen climate classification~\cite{kgmap} divides land into climate classes based on the seasonal patterns of temperature and precipitation. It is well suited as evidence for FKN because it describes the long-term behaviour of the same atmosphere that FKN forecasts, while its class boundaries are defined by experts. Since the climate of a place is tied to its weather, we expect \vz{} to already hold part of this knowledge. ET should complete this knowledge without harming what \vz{} has already learned.

We apply ET by fine-tuning all parameters of FKN for $20$ epochs at $1/10$ of the original learning rate, with the forecasting loss kept alongside the cross-entropy loss. Each patch is labelled with the K\"oppen class at its center~\cite{kgmap}. A $3^\circ\times3^\circ$ patch can contain several climate classes, so its label may describe only part of it. ET is robust to such noisy evidence~\cite{davvetas2022et}, and can therefore handle patches with mixed traits.

Figure~\ref{fig:et} compares \vz{} before and after ET. Before ET, some classes already form separate groups, e.g., Csb, which supports our expectation that \vz{} holds part of the climate knowledge. Other classes are mixed, as Dfb, Dfc, Dwb and Dwc share one large cloud, Af borders Am, and Aw overlaps with BSh. After ET, the large cloud separates by class, Af and Am form distinct groups, and Aw and BSh are separated with little overlap. The overall layout of the two panels stays largely the same, which suggests that ET strengthens the separation between classes without destroying the structure of \vz{}. Table~\ref{tab:cost} further supports this, as the ACC scores of FKN and FKN+ET differ by at most $0.001$.

\subsection{Accuracy cost at short leads}

\begin{table}[tb]
\centering
\footnotesize
\setlength{\aboverulesep}{0pt}
\setlength{\belowrulesep}{0pt}
\renewcommand{\arraystretch}{1.25}
\caption{ACC at short leads ($\uparrow$ is better).}\label{tab:cost}
\begin{tabular}{ll|rrrr}
\toprule
\textbf{Variable} & \textbf{Model} & \multicolumn{3}{c}{\textbf{Lead Days}} & \textbf{vs FCN1} \\*
\cmidrule(lr){3-5}
 &  & \textbf{0.25} & \textbf{1} & \textbf{2} &  \\
\midrule
\multirow[c]{3}{*}{\textbf{t2m}} & \textbf{FCN1} & \textbf{0.973} & \textbf{0.946} & \textbf{0.912} &  \\*
 & \textbf{FKN} & 0.952 & 0.930 & 0.890 & -2.1\% \\*
 & \textbf{FKN+ET} & 0.952 & 0.931 & 0.891 & -2.0\% \\
\midrule
\multirow[c]{3}{*}{\textbf{tcwv}} & \textbf{FCN1} & \textbf{0.989} & \textbf{0.957} & \textbf{0.901} &  \\*
 & \textbf{FKN} & 0.982 & 0.950 & 0.897 & -0.6\% \\*
 & \textbf{FKN+ET} & 0.983 & 0.950 & 0.898 & -0.6\% \\
\midrule
\multirow[c]{3}{*}{\textbf{t850}} & \textbf{FCN1} & \textbf{0.989} & \textbf{0.971} & \textbf{0.944} &  \\*
 & \textbf{FKN} & 0.978 & 0.959 & 0.926 & -1.4\% \\*
 & \textbf{FKN+ET} & 0.979 & 0.959 & 0.927 & -1.3\% \\
\midrule
\multirow[c]{3}{*}{\textbf{z500}} & \textbf{FCN1} & \textbf{0.999} & \textbf{0.996} & \textbf{0.987} &  \\*
 & \textbf{FKN} & 0.998 & 0.995 & 0.981 & -0.3\% \\*
 & \textbf{FKN+ET} & 0.998 & 0.995 & 0.982 & -0.2\% \\
\midrule
\multirow[c]{3}{*}{\textbf{q700}} & \textbf{FCN1} & \textbf{0.972} & \textbf{0.904} & 0.819 &  \\*
 & \textbf{FKN} & 0.959 & 0.893 & 0.819 & -0.9\% \\*
 & \textbf{FKN+ET} & 0.959 & 0.894 & \textbf{0.820} & -0.8\% \\
\bottomrule
\end{tabular}
\end{table}

Table~\ref{tab:cost} shows the ACC that FKN gives up at short leads in exchange for the abilities shown above. Averaged over the three leads, the ACC of FKN is $0.3\%$ to $2.1\%$ lower than that of FCN1, with the largest loss seen on t2m. Some loss of detail at short leads is expected. In Koopman theory~\cite{koopman}, representing a nonlinear system with a linear operator generally requires infinitely many dimensions, while the Koopman evolution layer has a fixed number of them. It therefore has to drop features that it cannot carry through all forecasted leads, even if they are useful at the shortest ones. ET adds no further cost, as FKN+ET is never below FKN in the table.

\section{Conclusions and Future Work}

We presented FourKoopNet, which stores the local weather trend in a latent \vz{}, and uses it to forecast any moment within the next $48\,\text{hours}$. We then evaluated its ability for inter-frame forecasting (\G{1}) and for forecasting up to S2S leads with only the decoder retrained (\G{2}), and tested whether \vz{} can be reused for transferring knowledge of the K\"oppen climate classes (\G{3}).

\G{1} and \G{2} test within-task generalisation. For \G{1}, FKN is trained on frames $6\,\text{hours}$ apart, but can also forecast the unseen hours within the first $6\,\text{hours}$. In the selected cases, its weather patterns are more plausible than those of linear interpolation. For \G{2}, with only the decoder retrained, FKN starts slightly behind FCN1, but overtakes it after $2$--$5$ days, with a small advantage in ACC from day $5$ to day $15$, and for longer in humidity.

\G{3} tests cross-task generalisation. Before evidence transfer of the K\"oppen climate classes, some classes already form separate groups in \vz{}, which suggests that \vz{} holds incomplete climate knowledge without seeing labels. After evidence transfer, more classes separate, while the ACC changes by at most $0.001$.

These abilities come at a small cost: at short leads, the ACC of FKN is $0.3\%$ to $2.1\%$ lower than that of FCN1. Overall, the results suggest that a latent that holds the weather trend helps with both kinds of generalisation.

\emph{Limitations.} The results come from one training run of each model and one test year (2022), without confidence intervals. Both models are trained at $1.5^\circ$ with a limited budget, so FCN1 is weaker than the published FourCastNet. In \G{1}, errors are compared relative to each model's error at $6\,\text{hours}$, and FKN receives the date and time, which FCN1 does not. In \G{2}, part of FKN's lower RMSE at long lead times comes from forecasts that move towards climatology. Beyond $48\,\text{hours}$, FKN is also unrolled, as FCN1 is, although with fewer steps. In \G{3}, the K\"oppen class is fixed by location, which FKN also receives in the decoder; location may therefore act as a confounder. We do not yet measure directly what information \vz{} holds. These points are addressed in ongoing work.

\emph{Future work.} First, this paper focuses on deterministic forecasting, while many frontier DLWP models learn to forecast ensembles~\cite{price2025gencast,bonev2025fcn3}. Extending FKN to ensembles may challenge some of our design choices. For example, FKN settles close to climatology at long leads, while the members of an ensemble need to stay different from each other. Nevertheless, \vz{} offers a new place to add perturbations, besides the initial state. Second, FKN is based on the first version of FourCastNet, while FourCastNet v2 uses Spherical Fourier Neural Operators (SFNOs)~\cite{bonev2023sfno}. We used the first version because of limited compute resources, and future research may bring Koopman evolution to larger models. Third, we tested cross-task generalisation only with evidence transfer. We chose it because it is robust to noisy evidence~\cite{davvetas2022et}, and future research may reuse \vz{} for tasks of more practical use.

\bibliography{custom}
\end{document}